\documentclass[journal]{IEEEtran}
\usepackage{iftex}\ifXeTeX\usepackage[T1]{fontenc}\fi

\usepackage{cite}
\providecommand{\citep}{\cite}

\usepackage{amsmath,amsfonts,bm}

\def\eqref#1{equation~\ref{#1}}

\def\1{\bm{1}}

\DeclareMathAlphabet{\mathsfit}{\encodingdefault}{\sfdefault}{m}{sl}
\SetMathAlphabet{\mathsfit}{bold}{\encodingdefault}{\sfdefault}{bx}{n}

\usepackage{amssymb}                %
\usepackage{graphicx}
\usepackage{booktabs}
\usepackage{array}
\usepackage{multirow}
\usepackage{url}
\usepackage{xcolor}
\definecolor{oursbox}{HTML}{B45BE0}   %
\definecolor{softgreen}{HTML}{548C64}
\usepackage{microtype}
\usepackage{capt-of}                %
\usepackage[hidelinks,breaklinks]{hyperref}

\AtBeginDocument{\setcounter{dbltopnumber}{1}}   %

\begin{document}
\bstctlcite{IEEEexample:BSTcontrol}

\title{
FlowMentor: A Generative Critic for RL and On-Policy Distillation in Text-to-Image Generation
}

\author{Zeeshan~Khan\qquad Xin~Yu\qquad Shizhe~Chen\qquad Cordelia~Schmid\\[2pt]
{\normalsize Inria, \'Ecole normale sup\'erieure, CNRS, PSL Research University}\\[1pt]
{\normalsize \textcolor{magenta}{\url{https://zeeshank95.github.io/flowmentor}}}}

\markboth{}{}

\IEEEtitleabstractindextext{%
\begin{abstract}
\linespread{1.10}\selectfont
Online reinforcement learning (RL) has proven effective for improving text-to-image (T2I) generation. However, most methods rely on external rewards that evaluate only the final image, providing no direct assessment of intermediate denoising states. Moreover, optimizing a single sparse reward can compromise other aspects of generation quality. Prior methods mitigate this through additional reward models or regularization, increasing the computational cost.
We introduce \emph{FlowMentor}, a framework for T2I post-training that unifies RL and on-policy distillation (OPD) through a single latent generative critic, termed the \emph{Mentor}. 
We adapt a pretrained flow-matching model into a dense discriminative evaluator for RL while preserving its generative capabilities to serve as a teacher for OPD. 
The Mentor is jointly optimized for image-text alignment and flow matching using a small set of high-quality image-text pairs and graded compositional negatives. During policy optimization, it provides dense alignment rewards and denoising targets directly in the policy's latent space.
Ablations show that OPD alone approaches the Mentor's performance, while RL alone surpasses it in compositional alignment but degrades visual quality. Joint training accelerates learning and improves alignment while preserving visual quality.
These gains scale to larger generators and increasingly complex compositions.
\emph{FlowMentor} with SD3.5-M outperforms prior RL and distillation methods across three benchmarks, while reducing policy training costs by over $10\times$ compared with multi-reward and multi-teacher approaches. On GenEval-2, \emph{FlowMentor} with FLUX.1-dev achieves a score of $64.5$, setting a new state of the art among open-weight models.
\end{abstract}

\vspace{0pt plus 1fill}
}

\IEEEaftertitletext{%
\vspace{-2.5\baselineskip}%
\begin{center}
\includegraphics[width=.97\textwidth]{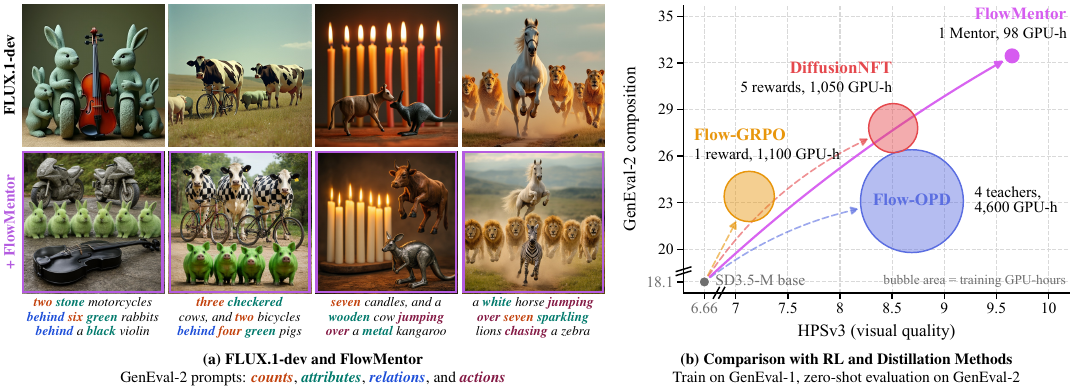}
\end{center}
\vspace{-0.6\baselineskip}
\setcounter{figure}{0}%
\captionof{figure}{\textbf{FlowMentor.} (a) Pretrained FLUX.1-dev (top) and FlowMentor (bottom) on GenEval-2 prompts. (b) Training on GenEval-1-style prompts improves composition and visual quality on GenEval-2, with substantially lower policy training cost than multi-reward DiffusionNFT and Flow-OPD.}
\label{fig:teaser}
\vspace{0.9\baselineskip}}

\maketitle
\IEEEdisplaynontitleabstractindextext
\IEEEpeerreviewmaketitle

\vspace{-13pt}
\newpage
\section{Introduction}\label{sec:intro}

\IEEEPARstart{R}{ecent} text-to-image diffusion and flow-matching models generate high-quality images but remain limited in their ability to faithfully follow user prompts, particularly those involving complex compositions like multiple objects, attributes, and spatial relations~\citep{ghosh2023geneval,kamath2025geneval2,huang2023t2i}. Online reinforcement learning (RL) provides an effective approach for improving image-text alignment by optimizing rewards on samples generated from the model's own distribution~\citep{black2023ddpo,fan2024dpok,liu2025flowgrpo,zheng2026diffusionnft}. 
Despite its success, online RL faces two challenges.

\begin{figure*}[!t]
\centering
\includegraphics[width=\textwidth]{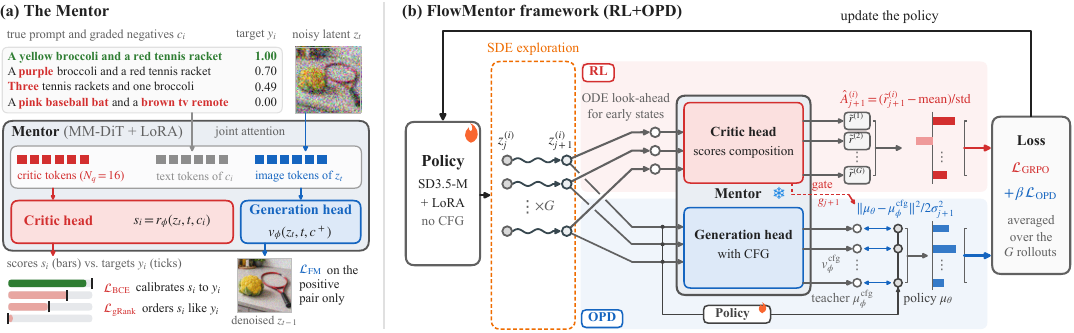}
\caption{(a) \textbf{The Mentor.} For each reference image, we construct prompts with varying degrees of compositional agreement. The critic predicts a score for each image--text pair directly from its noisy latent. The score and ranking losses supervise compositional assessment, while the flow-matching loss on the matched pair supervises generation. The assessment and flow-matching objectives update the same backbone adapters. (b) \textbf{FlowMentor framework (RL+OPD).} The policy samples $G$ trajectories without classifier-free guidance. The frozen Mentor scores the intermediate latent $z_{j+1}$ to provide the GRPO reward for the transition $z_j \rightarrow z_{j+1}$. The same score gates on-policy distillation of the Mentor's guided denoising prediction for the subsequent transition $z_{j+1} \rightarrow z_{j+2}$.}
\label{fig:mentor-training}
\label{fig:method}
\end{figure*}

The first challenge is to obtain dense, informative rewards throughout the denoising process.
Most existing RL methods rely on external reward models that evaluate only the final decoded image~\citep{black2023ddpo,fan2024dpok,liu2025flowgrpo}. For example, Flow-GRPO~\citep{liu2025flowgrpo} assigns the same advantage to all denoising transitions, making it difficult to assess their individual contributions to the final outcome. 
While intermediate rewards can improve temporal credit assignment, obtaining them from image-space reward models requires additional denoising and decoding~\citep{densegrpo2026}, introducing computational overhead. 

The other challenge is to mitigate reward over-optimization arising from the biases in reward models.
For example, optimizing compositional alignment rewards alone often degrades visual quality~\citep{gao2023overoptimization,skalse2022hacking}. 
Existing approaches address this problem by incorporating additional preference reward models~\citep{zheng2026diffusionnft}, distilling multiple specialist models~\citep{flowopd2026}, or regularizing the policy towards a reference model~\citep{liu2025flowgrpo,zhu2026crd}. 
However, regularization toward the pretrained model can slow policy learning by constraining the policy to the very distribution that RL seeks to improve, while optimizing multiple rewards complicates the search for a Pareto-optimal trade-off among competing objectives.

To overcome these challenges, we introduce \emph{FlowMentor}, a unified framework for reinforcement learning and on-policy distillation (OPD) using a latent generative critic (Fig.~\ref{fig:method}). We adapt a pretrained flow-matching generator into a \emph{Mentor} that serves as both a latent dense critic and an improved generative teacher. Using only a few thousand high-quality image-text pairs and graded compositional negatives, we train the Mentor by jointly optimizing image-text alignment and flow-matching objectives. 
FlowMentor exploits both capabilities of the Mentor during online policy optimization. Its critic provides dense rewards directly on intermediate latents, enabling timestep-specific advantages for group relative policy optimization (GRPO), while its denoising predictions provide on-policy distillation targets along the same trajectories. 
Both learning signals originate from a single model operating directly in the policy's latent space rather than in the pixel space, making training more efficient.

FlowMentor outperforms existing RL and distillation methods in both compositional accuracy and visual preference across three benchmarks (GenEval-1~\cite{ghosh2023geneval}, GenEval-2~\cite{kamath2025geneval2}, and T2I-CompBench++~\cite{huang2025compbench}), while requiring substantially less policy training compute (Fig.~\ref{fig:teaser}b).
Extensive ablations show that RL reinforces successful compositional generations through policy exploration, while OPD guides the policy toward the Mentor's improved generative distribution. Their combination enables the policy to substantially outperform its own Mentor in both compositional accuracy and visual quality.
We further demonstrate that FlowMentor scales to larger generators and more complex compositions. 
By expanding the Mentor's training dataset and optimizing the policy on GenEval-2-style prompts, FlowMentor with FLUX.1-dev achieves $64.5$ on GenEval-2, outperforming state-of-the-art methods.

Our main contributions are summarized as follows:
\begin{itemize}
\item We propose \emph{FlowMentor}, a unified framework for text-to-image post-training that combines reinforcement learning (RL) and on-policy distillation (OPD) through a single generative critic, termed the \emph{Mentor}. The Mentor provides dense alignment rewards for RL and high-quality denoising targets for OPD in the policy's latent space.

\item We transform a pretrained flow-matching model into a generative critic - \emph{Mentor} - by jointly optimizing image-text alignment and flow-matching objectives on a small set of high-quality image-text pairs and graded compositional negatives. This equips the Mentor with reliable alignment prediction capabilities across noise levels while improving its generative distribution.

\item \emph{FlowMentor} outperforms state-of-the-art methods across three benchmarks while substantially reducing policy training costs. Extensive ablations demonstrate the complementary strengths of RL and OPD. We further demonstrate that FlowMentor scales to larger generators and increasingly complex compositions.
\end{itemize}

\section{Related Work}
\label{sec:related}

\noindent\textbf{Compositional text-to-image generation.}
Counting, attribute binding, and spatial relations remain challenging for diffusion and flow-matching models~\citep{ghosh2023geneval,kamath2025geneval2,huang2023t2i,huang2025compbench}.
Existing approaches introduce spatial conditioning~\citep{li2023gligen}, modify attention during sampling~\citep{chefer2023attend}, or improve generation through inference-time scaling~\citep{kim2025inferencetimescaling,singhal2024fksteering,ma2025inferencetimediffusion} and post-training~\citep{wallace2024diffusiondpo,liu2025flowgrpo}.
Our approach focuses on post-training with online reinforcement learning and on-policy distillation, while the Mentor also enables efficient inference scaling via early candidate selection.

\noindent\textbf{Reinforcement learning and distillation.}
Diffusion models can be aligned with rewards through backpropagation~\citep{prabhudesai2023rewardbp,clark2023differentiablereward}, offline preference optimization~\citep{wallace2024diffusiondpo}, or online RL~\citep{black2023ddpo,fan2024dpok,liu2025flowgrpo}.
Online RL optimizes rewards on samples from the current policy, typically using terminal image evaluations.
MixGRPO~\citep{li2026mixgrpo} restricts stochastic sampling to a subset of denoising steps to improve training efficiency, and DenseGRPO~\citep{densegrpo2026} obtains intermediate rewards by completing partial denoising trajectories.
DiffusionNFT~\citep{zheng2026diffusionnft} uses reward-weighted forward-process optimization and combines multiple reward models for alignment across objectives.
Flow-GRPO and CRD~\citep{liu2025flowgrpo,zhu2026crd} regularize the policy toward a reference distribution, whereas Flow-OPD~\citep{flowopd2026} distills separately trained specialist policies into a single model.
In contrast, FlowMentor combines RL with on-policy distillation from a single model that provides both dense compositional rewards and denoising targets.

\noindent\textbf{Reward modeling.}
Image-space reward models such as PickScore~\citep{kirstain2023pickapic}, ImageReward~\citep{xu2024imagereward}, HPS~\citep{wu2023hpsv2,ma2025hpsv3}, MPS~\citep{zhang2024mps}, VisionReward~\citep{xu2024visionreward}, and UnifiedReward~\citep{wang2025unifiedreward} assess decoded images.
SPO~\citep{liang2024spo} introduces step-level preference supervision but retains image-space evaluation.
Latent reward models~\citep{zhang2025latentreward,slrm2025consistent,liu2026DinaLRM} instead use diffusion features to assess noisy latents, with a focus on human preference.

\noindent\textbf{Relation to DeFlowCritic.}
Our preliminary work, DeFlowCritic~\citep{khan2026deflowcritic}, introduced a latent critic that provides dense compositional rewards for online RL. In DeFlowCritic, flow matching served as an auxiliary objective to preserve the generative capabilities of the critic.
In this work, we extend the latent critic into a generative teacher and introduce FlowMentor, a unified framework for reinforcement learning and critic-gated on-policy distillation. We further investigate the interplay between discriminative and generative learning, the complementary roles of RL and OPD, and the ability of policies to surpass their own generative teachers. Finally, we expand the training dataset and demonstrate the scalability of our framework to larger generators and increasingly complex compositions. Our method FlowMentor achieves state-of-the-art performance across three benchmarks.

\section{Method}
\label{sec:method}

Our key idea is to adapt a pretrained flow-matching generator into a \emph{Mentor} by jointly optimizing image-text alignment and flow-matching objectives (Sec.~\ref{sec:mentor}). 
Then, in FlowMentor (Sec.~\ref{sec:mentorgrpo}), we freeze the Mentor and use it to supervise a separate generator, referred to as the \emph{policy}, through joint reinforcement learning (RL) and on-policy distillation (OPD). On trajectories sampled by the policy, the Mentor provides dense alignment rewards for RL and selectively guides denoising through OPD. 
Besides text-to-image post-training, we further show the Mentor enables efficient inference-time selection without updating the generator (Sec.~\ref{sec:mentor-inference}).

\subsection{Mentor: A Unified Latent Generative Critic}
\label{sec:mentor}

Given a noisy image latent $z_t$ at timestep $t$ and a text prompt $c$, the Mentor performs two complementary tasks. As a critic, it predicts a scalar image-text alignment score $r_\phi(z_t,t,c)\in[0,1]$. As a generative teacher, it predicts the denoising velocity $v_\phi(z_t,t,c)$. Both tasks share the same flow-matching backbone and trainable adapters, allowing discriminative supervision to directly influence the representations used for generation.
\subsubsection{\textbf{Architecture}}

Following SLRM~\citep{slrm2025consistent} and DeFlowCritic~\citep{khan2026deflowcritic}, we use the SD3.5-Medium MM-DiT~\citep{esser2024sd35} as our default backbone (Fig.~\ref{fig:mentor-training}a). We freeze the pretrained weights and introduce LoRA adapters~\citep{hu2022lora} in the attention projections and feed-forward layers of each transformer block. For compositional assessment, we additionally insert $N_q$ learnable critic tokens into the text stream. Through joint attention, these tokens aggregate information from both the text and the noisy image latent throughout the network.

\noindent\textbf{Critic prediction.}
After the final transformer block, the critic tokens are mean-pooled and passed through a lightweight MLP followed by a sigmoid $\sigma$:
\begin{equation}
r_\phi(z_t,t,c)=\sigma\big(\mathrm{MLP}\big(\tfrac{1}{N_q}\textstyle\sum_{k=1}^{N_q} q_k^{(L)}(z_t,t,c)\big)\big),
\label{eq:reward}
\end{equation}
where $q_k^{(L)}$ is the $k$-th critic token after the last transformer block. The critic thus operates directly on the noisy latent, without VAE decoding.

\noindent\textbf{Generative prediction.}
We retain the original velocity prediction head of the flow-matching backbone, $v_\phi(z_t,t,c)$. During Mentor training, a single forward pass produces both alignment scores and velocity predictions, allowing discriminative and generative supervision to jointly update the shared LoRA adapters. The resulting denoiser serves as both a standalone generator and a generative teacher for on-policy distillation.

\begin{figure*}[!t]
\centering
\includegraphics[width=1.00\textwidth]{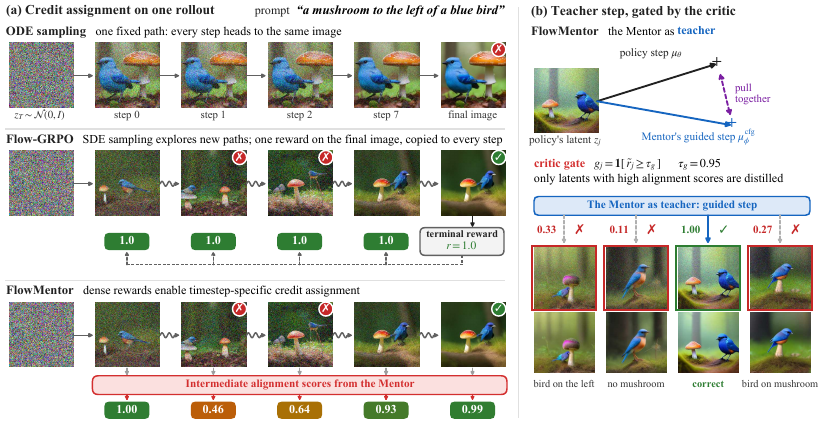}
\caption{\textbf{Dense rewards and critic-gated distillation.} (a) Flow-GRPO uses one terminal reward per trajectory; FlowMentor estimates composition at intermediate states to obtain timestep-specific advantages. (b) The policy and Mentor predict transition means from the same state $z_j$. Distillation is applied when the critic score at $z_j$ meets the threshold (Eq.~\ref{eq:opd}).}

\label{fig:two-signals}
\end{figure*}

\subsubsection{\textbf{Training Objective}}
\label{sec:reward-loss}

For each reference image, we sample six prompts from its set of graded compositional negatives and a timestep $t$ uniformly from $[t_{\min},t_{\max}]$. We choose this interval to cover the noise levels at which the critic scores latents directly during policy training. At very high noise levels, compositional details get harder to distinguish, so we use a short denoising look-ahead before scoring (Sec.~\ref{sec:mentorgrpo}). We evaluate the matched prompt and the sampled negatives against the same noisy latent $z_t$. For each prompt $c_i$ with target score $y_i \in [0,1]$, the critic predicts $s_i=r_\phi(z_t,t,c_i)$. We jointly optimize three objectives:

\begin{equation}
\mathcal{L}_{\phi}
=
\mathcal{L}_{\mathrm{BCE}}
+ \lambda_{\mathrm{rank}}\mathcal{L}_{\mathrm{gRank}}
+ \mathcal{L}_{\mathrm{FM}}.
\label{eq:reward-loss}
\end{equation}
The first two losses supervise compositional assessment, while the third adapts the denoiser to high-quality reference images. All three update the shared LoRA parameters. We analyze their respective effects on assessment and generation in Sec.~\ref{sec:mentor-analysis}.

\noindent\textbf{Score prediction loss $\mathcal{L}_{\mathrm{BCE}}$.}
We use soft binary cross-entropy with the continuous compositional targets:
$\mathcal{L}_{\mathrm{BCE}}=-\mathbb{E}_i\big[y_i\log s_i+(1-y_i)\log(1-s_i)\big]$.
The graded targets supervise the score according to the degree of image-text agreement, rather than treating every mismatch as equally incorrect.

\noindent\textbf{Ranking loss $\mathcal{L}_{\mathrm{gRank}}$.}
The score loss supervises each pair independently. We additionally enforce the relative ordering of prompts associated with the same image using a graded RankNet-style objective~\citep{burges2005ranknet}:
\begin{equation}
\mathcal{L}_{\mathrm{gRank}}
=
\mathbb{E}_{I}
\frac{\sum_{(i,j):\,y_i>y_j}(y_i-y_j)\,\mathrm{softplus}\big(-\tfrac{s_i-s_j}{\tau_r}\big)}
     {\sum_{(i,j):\,y_i>y_j}(y_i-y_j)},
\label{eq:grank}
\end{equation}
where we average over reference images $I$ and compare prompts paired with the same image. The weight $y_i-y_j$ emphasizes pairs with larger differences in compositional correctness. We use temperature $\tau_r=0.15$.

\noindent\textbf{Flow-matching loss $\mathcal{L}_{\mathrm{FM}}$.}
To adapt the generative distribution, we train the denoiser with a weighted flow-matching objective on matched image--text pairs:
\begin{equation}
\mathcal{L}_{\mathrm{FM}}
=
\mathbb{E}_{t,z_t,c^+}
\big[w(t)\,\|v_\phi(z_t,t,c^+)-u_t(z_t\mid z_0)\|_2^2\big],
\label{eq:fm-anchor}
\end{equation}
To emphasize the noisier states encountered during the early stages of policy generation, where the Mentor provides on-policy distillation targets, we weight the flow-matching loss using $w(t)=1+\alpha_{\mathrm{ramp}}\frac{t-t_{\min}}{t_{\max}-t_{\min}}$, with $\alpha_{\mathrm{ramp}}=2.0$.

\subsubsection{\textbf{Training Dataset Construction}}
\label{sec:reward-data}

Existing preference datasets such as Pick-a-Pic~\citep{kirstain2023pickapic} and HPDv3~\citep{ma2025hpsv3} contain images of varying visual quality and alignment, with large-scale preference annotations used to learn these distinctions. We take a different approach: we restrict our training data to only high-quality images and learn compositional alignment by varying their associated prompts. This decouples alignment supervision from visual quality, while allowing the same positive image-text pairs to define an improved target distribution for generative training. To this end, we construct a high-quality dataset named \textsc{GPT-Image-Composition}.

\noindent\textbf{Positive image-text pairs.}
We construct prompts that combine objects with counts, attributes, spatial relations, and action verbs, following the structure of GenEval-1~\citep{ghosh2023geneval} and GenEval-2~\citep{kamath2025geneval2} prompts, and generate corresponding images using GPT-Image-1.5 and 2.5. We use Qwen3-VL-32B-Instruct~\citep{Qwen3-VL} to verify whether each generated image satisfies the compositional constraints specified in its prompt, discarding approximately $25$-$30\%$ of generations with compositional errors. Each retained image $I$ and its corresponding prompt $c^+$ form a positive pair with target score $y=1$. These pairs serve as positive examples for alignment assessment and as training samples for flow matching.

\noindent\textbf{Graded compositional negatives.}
For each retained image, we construct negative examples by modifying its prompt rather than generating additional images. This allows us to introduce controlled compositional errors while keeping visual quality fixed, encouraging the critic to focus on image-text alignment rather than differences in image quality. Each negative changes one or more facts stated in the prompt: an object, a count, an attribute, a spatial relation, or an action. We assign each negative prompt a graded alignment score $y=0.7^m$, where $m$ denotes the cumulative mismatch penalty. Each incorrect attribute, spatial relation, or action contributes $1$ to $m$. A count discrepancy of $d$ contributes $d$, while a missing object contributes $6$. We sum the penalties for all mismatches in a prompt. For example, a count error of one and an incorrect spatial relation give $m=2$ and $y=0.49$. If the prompt and image share no objects, we assign $y=0$. Fig.~\ref{fig:mentor-training}a illustrates the resulting supervision. Unlike binary preference labels, the graded scores distinguish partial agreement from more substantial compositional errors. Both positive and negative pairs supervise the critic; however, only positive pairs supervise the denoiser.

\subsection{FlowMentor: Joint RL and On-Policy Distillation}
\label{sec:mentorgrpo}

The frozen Mentor supervises the policy on its own trajectories. The critic provides dense compositional rewards for GRPO, and the denoiser provides targets for OPD. The first objective allows the policy to discover improved compositions through exploration, while the second encourages its transitions to follow an improved generative distribution (Fig.~\ref{fig:method}b).

\noindent\textbf{Rollouts.}
We follow Flow-GRPO~\citep{liu2025flowgrpo} and sample a group of $G$ trajectories for each prompt $c$. Let $z_j=z_{t_j}$ denote the latent at sampler index $j$, with timesteps ordered from high to low noise. Following MixGRPO~\citep{li2026mixgrpo}, we restrict stochastic sampling to a contiguous window $\mathcal{W}$ of $W$ transitions and use deterministic ODE sampling elsewhere. Stochastic transitions use coefficients-preserving sampling (CPS)~\citep{wang2025coefficients}. The window is sampled uniformly from the eligible transitions. The policy is sampled without classifier-free guidance (CFG), requiring one network evaluation per denoising step. For a stochastic transition from $z_j$ to $z_{j+1}$, the importance ratio is

\begin{equation}
\rho_j=\frac{\pi_\theta(z_{j+1}\mid z_j,c)}{\pi_{\theta_{\mathrm{old}}}(z_{j+1}\mid z_j,c)},
\label{eq:ratio}
\end{equation}
The clipped GRPO objective is
\begin{equation}
\begin{aligned}
\mathcal{L}_{\mathrm{GRPO}}
= -\mathbb{E}_{j\in\mathcal{W}}\Big[
&\min\Big(\rho_j\hat{A}_{j+1},\\
&\operatorname{clip}(\rho_j,1-\epsilon,1+\epsilon)
\hat{A}_{j+1}\Big)\Big].
\end{aligned}
\label{eq:grpo}
\end{equation}

\noindent\textbf{Dense latent rewards from the Mentor.}
Flow-GRPO assigns each trajectory a reward based on its final decoded image, and uses the same group-relative advantage for all of its stochastic transitions. However, stochastic exploration can create or break a composition at different denoising steps, which a single final reward cannot capture (Fig.~\ref{fig:two-signals}a). We instead evaluate the destination latent of each rewarded transition using the Mentor. For states within the reliable scoring range, we apply the critic directly. For earlier, noisier states, we first perform a short deterministic ODE look-ahead to a timestep $t^\star$ at which compositional assessment is more reliable.

For each trajectory $i$ and stochastic transition $j\in\mathcal{W}$, we define the alignment score for both the starting and destination states, $k\in\{j,j+1\}$, as

\begin{equation}
    \tilde r^{(i)}_{k}
    =
    \begin{cases}
    r_\phi\big(z^{(i)}_{k},\, t_k,\, c\big), & t_k \in \mathcal{S},\\[2pt]
    r_\phi\big(\mathrm{ODE}_{t_k \rightarrow t^\star}(z^{(i)}_{k}),\, t^\star,\, c\big), & \text{otherwise},
    \end{cases}
    \label{eq:ode-reward}
\end{equation}
where $\mathrm{ODE}_{t_k\rightarrow t^\star}$ denotes a deterministic Euler rollout from $t_k$ to $t^\star$. Here, $\mathcal{S}$ denotes the set of timesteps at which the critic scores the latent directly. We compute the group-relative advantage independently at each destination index:

\begin{equation}
\hat A^{(i)}_{k}=\frac{\tilde r^{(i)}_{k}-\mu_{r,k}}{\sigma_{r,k}+\epsilon_{\mathrm{std}}},
\label{eq:advantage}
\end{equation}
where $\mu_{r,k}$ and $\sigma_{r,k}$ are the mean and standard deviation of the rewards across the $G$ trajectories, and $\epsilon_{\mathrm{std}}$ is a numerical stabilizer. For each transition $z_j^{(i)}\rightarrow z_{j+1}^{(i)}$, the GRPO objective in Eq.~\ref{eq:grpo} uses the advantage $\hat A_{j+1}^{(i)}$ computed at the destination state. Consequently, a trajectory can receive different advantages at different denoising steps, enabling finer temporal credit assignment.

\noindent\textbf{On-policy distillation from the Mentor.}
Optimizing compositional rewards alone does not provide direct supervision for visual quality. Instead of adding a second reward model, we distill the generative distribution of the Mentor. Unlike regularization toward the pretrained backbone, the Mentor provides a stronger reference that has already been adapted to compositional generation.

For each stochastic transition $j$ selected for distillation, we evaluate the policy and the frozen Mentor on the same policy-generated latent $z_j$. We use CFG for the Mentor's prediction but not for the policy, thereby distilling guided predictions into an unguided policy. The corresponding Gaussian transition distributions from $z_j$ to $z_{j+1}$ share the same variance $\sigma_j^2$, with means $\mu_\theta(z_j,t_j,c)$ and $\mu_\phi^{\mathrm{cfg}}(z_j,t_j,c)$. Their KL divergence reduces to a variance-weighted squared distance between the transition means. To avoid transferring the Mentor's generative inaccuracies to the policy, we apply distillation selectively to intermediate states with high alignment scores using a binary gate (Fig.~\ref{fig:two-signals}b):

\begin{equation}
    \mathcal{L}_{\mathrm{OPD}}
    =
    \mathbb{E}_{j \in \mathcal{W}}\Big[
    g_j\,\tfrac{1}{2\sigma_j^2}\,
    \big\|\mu_\theta(z_j,t_j,c) - \mu^{\mathrm{cfg}}_\phi(z_j,t_j,c)\big\|_2^2
    \Big],
    \label{eq:opd}
\end{equation}
where $g_j=\mathbf{1}[\tilde r_j\geq\tau_g]$, with $\tau_g=0.95$. The gate uses the alignment score of the starting state $z_j$, computed directly or through ODE look-ahead following Eq.~\ref{eq:ode-reward}. We stop gradients through the gate. Distillation is restricted to states with high predicted compositional correctness: at a state with an incorrect composition, imitating the Mentor may preserve the error, whereas removing the distillation constraint allows RL to explore alternatives.

Importantly, we use the Mentor as a teacher for on-policy distillation, evaluating its denoising predictions on trajectories generated by the current policy rather than the Mentor itself. This allows the policy to receive generative supervision on its own evolving distribution.

\noindent\textbf{Joint objective.}
We jointly optimize RL and OPD on the same policy-generated trajectories:
$\mathcal{L}=\mathcal{L}_{\mathrm{GRPO}}+\beta\,\mathcal{L}_{\mathrm{OPD}}$.
RL exploits the Mentor's discriminative capabilities to improve alignment, while OPD guides the policy towards its improved generative distribution. Since the Mentor can recognize correct compositions that it cannot reliably generate itself, RL allows the policy to improve beyond the Mentor's generative capabilities. We analyze the complementary roles of both objectives in Sec.~\ref{sec:ablations}.

After the main training phase, we perform a short refinement phase to improve visual quality: RL is unchanged, and distillation is applied only to two late transitions, $t=465\rightarrow278$ and $t=278\rightarrow9$, gated by the critic.
Restricting distillation to these late steps lets the Mentor guide the appearance of fine details while leaving earlier decisions about the composition to RL.

\subsection{Efficient Inference-Time Scaling with the Mentor}
\label{sec:mentor-inference}
The latent critic can also be used for inference-time selection without updating the generator. We partially denoise $K$ candidates from independent initial noises up to a scoring timestep $t^\star$, evaluate their compositional scores with $r_\phi$, and complete only the highest-scoring candidate using the ODE sampler. Unlike selection based on final decoded images, this approach avoids completing and decoding the remaining $K-1$ candidates. For a sampler with $T$ steps, scoring after $m$ steps requires $Km$ denoising steps across the candidates and $T-m$ more for the selected candidate. This saves $(K-1)(T-m)$ denoising steps. Scoring earlier increases these savings, but the critic must then distinguish compositions at higher noise levels. We compare early selection with CLIPScore~\citep{hessel2021clipscore} on fully decoded images in Sec.~\ref{sec:main}.

\begin{figure*}[!t]
  \centering
  \includegraphics[width=0.86\textwidth]{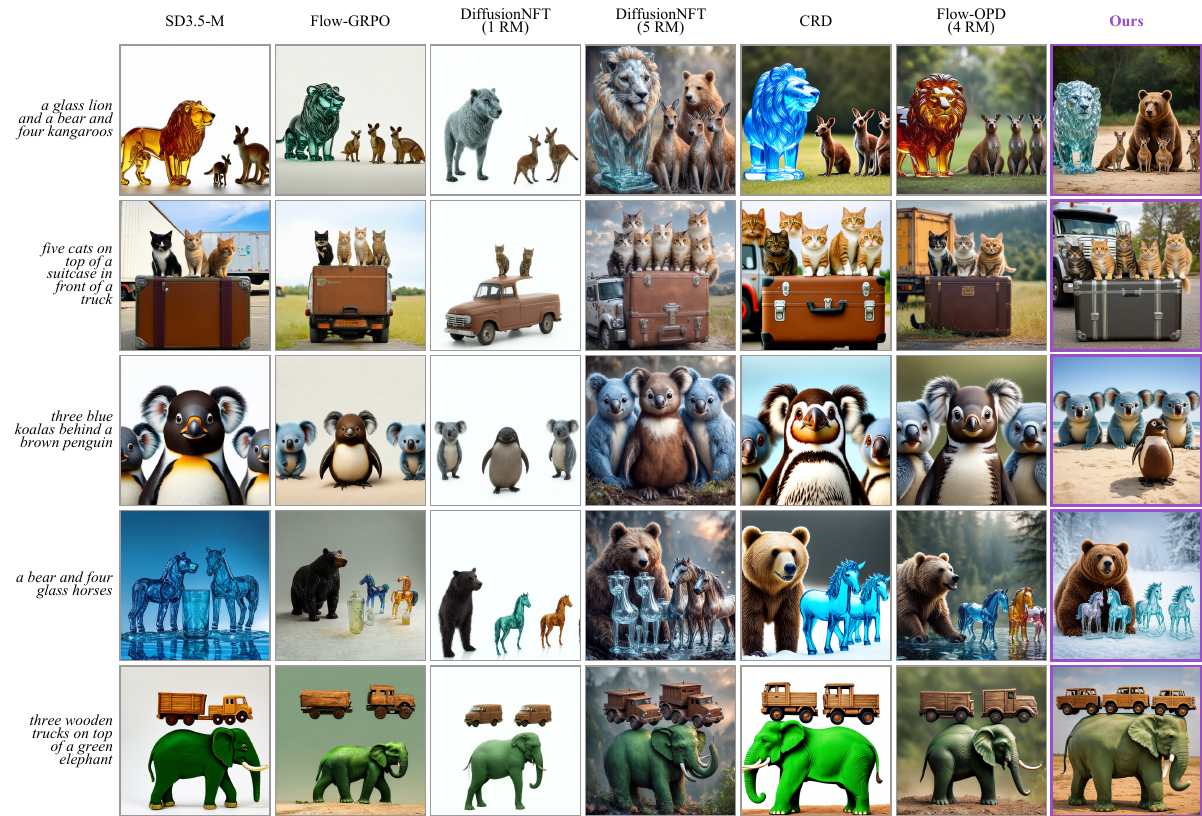}
  \caption{\textbf{Qualitative comparison on GenEval-2 prompts.} We compare pretrained SD3.5-M with the policies in Table~\ref{tab:main}, all trained on GenEval-1-style compositional prompts. Purple frames indicate FlowMentor. Selected examples illustrate improvements in counting, material attributes, and spatial relations.}
  \label{fig:qualitative}
\end{figure*}

\section{Experiments}
\label{sec:experiments}
\setcounter{dbltopnumber}{1}\setcounter{topnumber}{1}

\setlength{\textfloatsep}{10pt plus 2pt minus 1pt}
\setlength{\dbltextfloatsep}{13pt plus 2pt minus 1pt}

\subsection{Experimental Setup}
\label{sec:setup}

\noindent\textbf{Benchmarks and metrics.}
We evaluate compositional generation on GenEval-1~\citep{ghosh2023geneval}, GenEval-2~\citep{kamath2025geneval2}, and T2I-CompBench++~\citep{huang2025compbench}. For both GenEval benchmarks, we adopt the Soft-TIFA geometric mean (Soft-TIFA$_{\mathrm{GM}}$) introduced in GenEval-2 for its superior alignment with human judgments~\citep{kamath2025geneval2}. On GenEval-1, we report the macro-average across all six categories covering $553$ evaluation prompts. On GenEval-2, we report the average over all the $800$ evaluation prompts containing $3$ to $10$ atomic constraints, where a single prompt combines up to three object classes, $20$ object instances, three attributes, and two spatial or action relations.
For T2I-CompBench++, we average the official category scores computed using the official metrics BLIP-VQA, UniDet, and CLIPScore over $300$ prompts per category, covering color, shape, texture, 2D and 3D spatial relations, numeracy, and non-spatial relations.
We report HPSv3~\citep{ma2025hpsv3} as a measure of visual preference on all three benchmarks. Importantly, FlowMentor uses neither the GenEval metrics nor HPSv3 as training rewards, allowing us to assess whether improvements generalize beyond the reward optimized during training.

\noindent\textbf{Training settings.}
We consider two training settings to study the generalization and scalability of FlowMentor. 1) GE-1 setting: We train the Mentor on $7.6$K images and $107$K negative prompts (Sec.~\ref{sec:reward-data}) and optimize the policy on GenEval-1-style prompts. This setting allows us to compare with baselines and evaluate zero-shot transfer to more complex compositions on T2I-CompBench++ and GenEval-2. 2) GE-2 setting: we investigate whether FlowMentor benefits from training directly on more complex compositions. We add $8.1$K images paired with prompts containing $4$ to $10$ constraints, bringing the totals to $15.7$K images and $261$K negative prompts. We train the policy on GenEval-2-style prompts and hold out the benchmark prompts for evaluation.

\noindent\textbf{Baselines.}
We compare FlowMentor with Flow-GRPO~\citep{liu2025flowgrpo}, its guidance-free variant Flow-GRPO-Fast, DiffusionNFT~\citep{zheng2026diffusionnft} with one or five rewards, CRD~\citep{zhu2026crd}, and Flow-OPD~\citep{flowopd2026}, which distills four specialist policies.
The compositional training prompts in this comparison follow GenEval-1 templates. Multi-reward DiffusionNFT and Flow-OPD also use prompts from other tasks and human preference datasets. The five rewards in DiffusionNFT are GenEval-1, OCR, PickScore, CLIPScore, and HPSv2.1.
We train Flow-GRPO-Fast and single-reward DiffusionNFT using their official implementations and evaluate the released checkpoints of the other baselines.

\noindent\textbf{Mentor training.}
We describe the default configuration for SD3.5-Medium (SD3.5-M) in the GE-1 setting. We train rank-$32$ LoRA adapters ($\alpha=64$) in the attention and feed-forward layers, together with $16$ critic tokens and the MLP critic head. The pretrained backbone remains frozen. We sample timesteps from $[t_{\min},t_{\max}]=[240,790]$ and use learning rates of $10^{-4}$ for the head and $3\times10^{-5}$ for the adapters. We set $\lambda_{\mathrm{rank}}=0.2$, $\tau_r=0.15$, and $\alpha_{\mathrm{ramp}}=2.0$. Training the Mentor for $10$ epochs with a batch size of $18$ takes approximately $9$ H100 GPU-hours. To support CFG for guided distillation, we drop the prompt for $10\%$ of the images in the flow-matching loss.

\begin{table*}[!t]
\caption{Comparison of RL and distillation methods with SD3.5-M. All methods use GenEval-1-style prompts for compositional training. GenEval-2 and T2I-CompBench++ measure zero-shot transfer. \#RM/T denotes the number of reward models or teachers. GPU-h denotes approximate policy training cost.}
\label{tab:main}
\centering
\footnotesize
\setlength{\tabcolsep}{2.4pt}
\begin{tabular*}{\textwidth}{@{\extracolsep{\fill}}lcc rr rr rr r@{}}
\toprule
& & & \multicolumn{2}{c}{GenEval-1} & \multicolumn{2}{c}{GenEval-2} & \multicolumn{2}{c}{T2I-CompBench++} & \\
\cmidrule(lr){4-5}\cmidrule(lr){6-7}\cmidrule(lr){8-9}
Method & \#RM/T & Policy CFG & Comp.$\uparrow$ & HPSv3$\uparrow$ & Comp.$\uparrow$ & HPSv3$\uparrow$ & Comp.$\uparrow$ & HPSv3$\uparrow$ & GPU-h$\downarrow$ \\
\midrule
SD3.5-M (base) & -- & -- & 76.0 & 7.84 & 18.1 & 6.66 & 52.4 & 7.76 & -- \\
\midrule
Flow-GRPO & 1 & \checkmark & 94.7 & 9.49 & 23.4 & 7.13 & 59.4 & 9.26 & 1,100 \\
Flow-GRPO-Fast & 1 & $\times$ & 94.1 & 6.34 & 22.7 & 4.45 & 58.6 & 5.71 & 100 \\
DiffusionNFT (1R) & 1 & $\times$ & 94.0 & 6.31 & 16.6 & 3.90 & 54.1 & 4.22 & 100 \\
CRD & 1 & $\times$ & 92.9 & 9.43 & 24.0 & 7.52 & 58.6 & 9.15 & 140 \\
DeFlowCritic & 1 & $\times$ & 92.8 & 10.49 & 21.4 & 8.07 & 59.4 & 10.34 & 90 \\
\midrule
Flow-OPD & 4 & \checkmark & 92.7 & 10.74 & 23.1 & 8.69 & 59.2 & 10.27 & 4,600 \\
DiffusionNFT (5R) & 5 & $\times$ & 94.6 & 9.92 & 27.8 & 8.51 & 59.7 & 10.13 & 1,050 \\
\midrule
\textbf{FlowMentor} & 1 & $\times$ & \textbf{94.9} & \textbf{11.43} & \textbf{32.4} & \textbf{9.65} & \textbf{60.9} & \textbf{10.60} & 98 \\
\bottomrule
\end{tabular*}
\end{table*}

\noindent\textbf{On-policy training.}
We train the policy using groups of $22$ rollouts, each with $10$ denoising steps at $512\times512$ resolution. We restrict stochastic sampling to a window of three consecutive transitions within the first eight steps and use a CPS noise level of $0.8$. The Mentor scores latents directly at timesteps $\mathcal{S}=\{707,602,465,278\}$, corresponding to sampler indices $5$-$8$. For earlier states, we use ODE look-ahead to $t^\star=602$. 
We sample the policy without classifier-free guidance (CFG) and use a CFG scale of $4.5$ for the Mentor's distillation targets. We use AdamW with a learning rate of $3\times10^{-4}$ and maintain an exponential moving average of the policy weights. We set the GRPO clipping range to $10^{-5}$, the OPD weight to $\beta=0.02$, and the gate threshold to $\tau_g=0.95$.

For SD3.5-M in the GE-1 setting, we jointly optimize RL and OPD for $1{,}000$ steps, followed by $80$ refinement steps. RL training takes approximately $98$ H100 GPU-hours. In the GE-2 setting, we train the SD3.5-M policy for $3{,}200$ steps. For FLUX.1-dev, we perform $420$ policy updates in the GE-1 setting and $1{,}220$ updates in total in the GE-2 setting. Unless otherwise specified, we evaluate the learned policies using $40$ denoising steps without CFG, as it gets distilled during training.

\subsection{Comparison with state-of-the-art methods}
\label{sec:main}

\noindent\textbf{Alignment and visual quality.}
FlowMentor outperforms all competing RL and distillation methods in both compositional accuracy and visual quality across all three benchmarks (Table~\ref{tab:main}). On GenEval-1, FlowMentor achieves the highest composition score of $94.9$ and HPSv3 score of $11.43$. While single-reward methods such as Flow-GRPO-Fast and DiffusionNFT improve alignment at the expense of visual quality, FlowMentor improves both metrics simultaneously, even outperforming DiffusionNFT trained with multiple composition and preference rewards and Flow-OPD that distills multiple specialist teachers.

\noindent\textbf{Zero-shot transfer.}
Despite training only on GenEval-1-style prompts, FlowMentor generalizes well to the more complex compositions of GenEval-2. It achieves the highest composition score of $32.4$ and HPSv3 score of $9.65$, outperforming the strongest baseline for each metric by $4.6$ and $0.96$ points, respectively. Fig.~\ref{fig:qualitative} illustrates these improvements on complex prompts involving multiple objects, attributes, and spatial relations. The gains extend to T2I-CompBench++, which uses different prompts and evaluators. FlowMentor achieves $60.9$ in composition and $10.60$ in HPSv3, improving on the best baseline for each metric by $1.2$ and $0.33$, respectively. Compared with our preliminary work DeFlowCritic~\citep{khan2026deflowcritic}, which uses only RL, FlowMentor improves GenEval-2 composition from $21.4$ to $32.4$ and HPSv3 from $8.07$ to $9.65$ at a similar policy training cost.

\begin{table}[!t]
\caption{Inference-time selection on GenEval-2. Time is measured per output image.}
\label{tab:its_ge2}
\centering
\footnotesize
\setlength{\tabcolsep}{2pt}
\begin{tabular*}{\columnwidth}{@{\extracolsep{\fill}}lcrrr@{}}
\toprule
Selector & $K$ & Seconds$\downarrow$ & Comp.$\uparrow$ & HPSv3$\uparrow$ \\
\midrule
None & 1 & 1.4 & 18.1 & 6.66 \\
CLIPScore~\citep{hessel2021clipscore} & 8 & 7.3 & 21.95 & 6.58 \\
CLIPScore~\citep{hessel2021clipscore} & 16 & 14.2 & 23.30 & 6.48 \\
\midrule
Mentor & 8 & 4.2 & 28.93 & 7.33 \\
Mentor & 16 & 7.4 & \textbf{32.24} & \textbf{7.55} \\
\bottomrule
\end{tabular*}
\end{table}

\begin{table}[h]
\caption{Latent reward methods. We use the original GenEval-1 detector for compositional accuracy evaluation to compare with prior methods. HPS scores use Pick-a-Pic prompts. Reward data counts preference pairs unless marked as images.}
\label{tab:latent}
\centering
\footnotesize
\setlength{\tabcolsep}{2pt}
\begin{tabular*}{\columnwidth}{@{\extracolsep{\fill}}llccc@{}}
\toprule
 & & GenEval-1 & \multicolumn{2}{c}{Pick-a-Pic prompts} \\
\cmidrule(lr){3-3}\cmidrule(l){4-5}
Method & Reward data & Detector$\uparrow$ & HPSv2.1$\uparrow$ & HPSv3$\uparrow$ \\
\midrule
\multicolumn{5}{@{}l}{\textit{SD3-M}} \\
Base model & -- & 67.29 & 28.74 & -- \\
LPO~\citep{zhang2025latentreward} & Pick-a-Pic, 0.17M & 68.63 & 30.44 & -- \\
\midrule
\multicolumn{5}{@{}l}{\textit{SD3.5-M}} \\
Base model & -- & 55.34 & 27.15 & 8.29 \\
SLRM/TAPO~\citep{slrm2025consistent} & Pick-a-Pic, 0.58M & 68.93 & 32.01 & 9.89 \\
DiNa-LRM~\citep{liu2026DinaLRM} & HPDv3, 0.8M & 68.15 & \textbf{32.41} & 9.69 \\
DeFlowCritic~\citep{khan2026deflowcritic} & 5K images & 90.65 & 30.71 & 9.62 \\
\textbf{FlowMentor} & 7.6K images & \textbf{92.68} & 30.90 & \textbf{10.17} \\
\bottomrule
\end{tabular*}
\end{table}

\newcommand{\shw}{0.152\textwidth}
\newcommand{\shimg}[1]{\includegraphics[width=\shw]{#1.jpg}}
\newcommand{\shours}[1]{{\setlength{\fboxsep}{0pt}\setlength{\fboxrule}{1.1pt}\color{oursbox}\fbox{\includegraphics[width=\dimexpr\shw-2.2pt\relax]{#1.jpg}}}}
\newcommand{\shrow}[1]{\rotatebox{90}{\parbox{\shw}{\centering\footnotesize\textbf{#1}}}}
\newcommand{\shprompt}[1]{\parbox[t]{\shw}{\centering\scriptsize\itshape #1}}
\begin{figure*}[t]
\centering
\setlength{\tabcolsep}{1.3pt}
\begin{tabular}{@{}c@{\hspace{3pt}}cccccc@{}}
\shrow{FLUX.1-dev} & \shimg{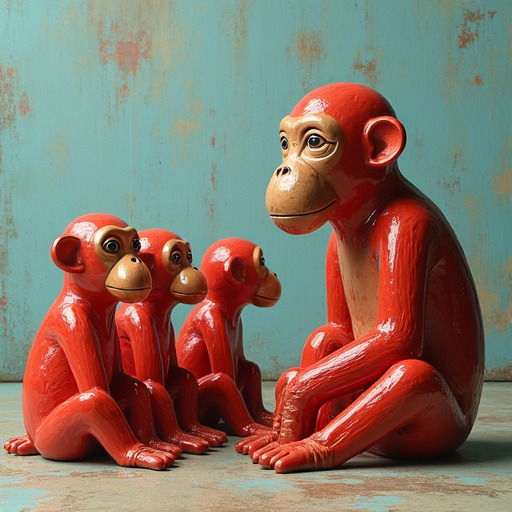} & \shimg{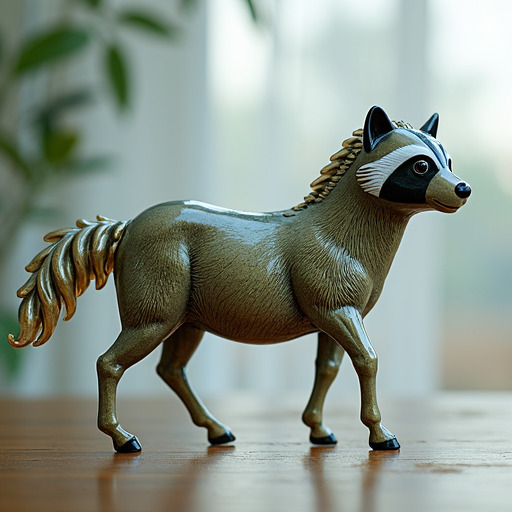} & \shimg{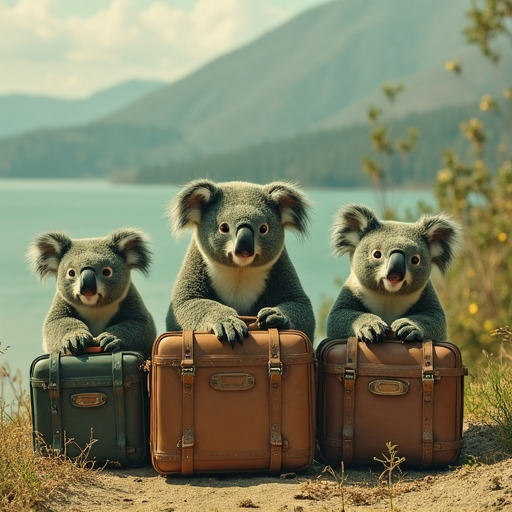} & \shimg{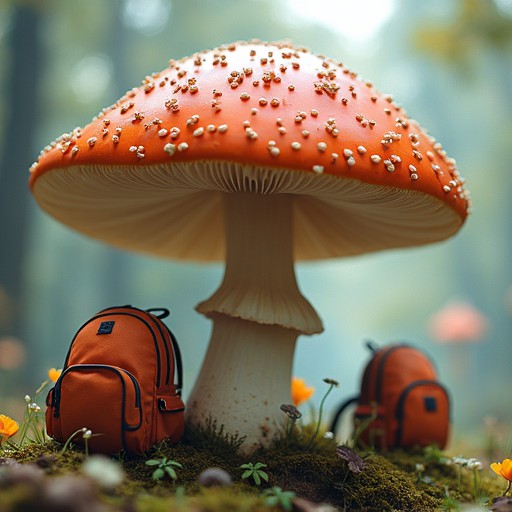} & \shimg{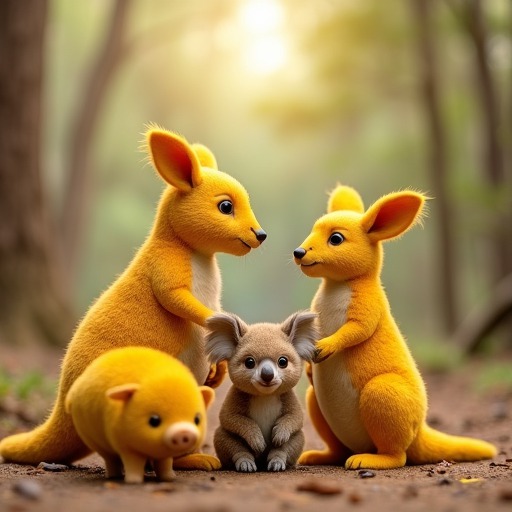} & \shimg{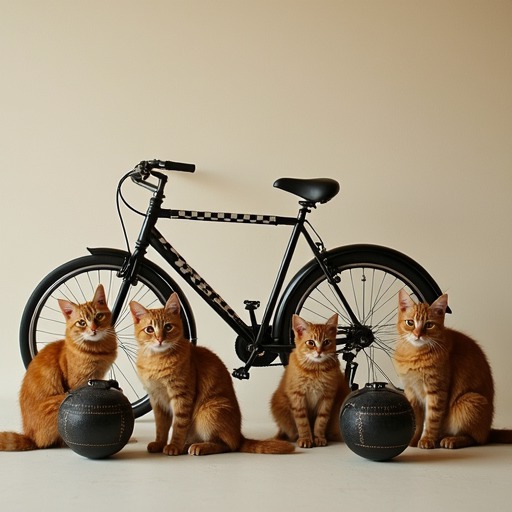} \\
\shrow{\textcolor{oursbox}{+ FlowMentor}} & \shours{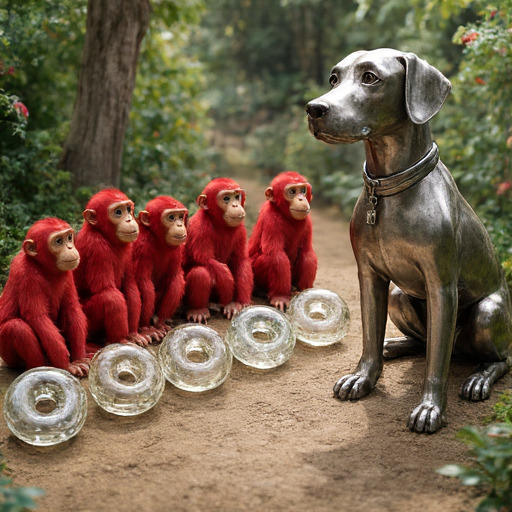} & \shours{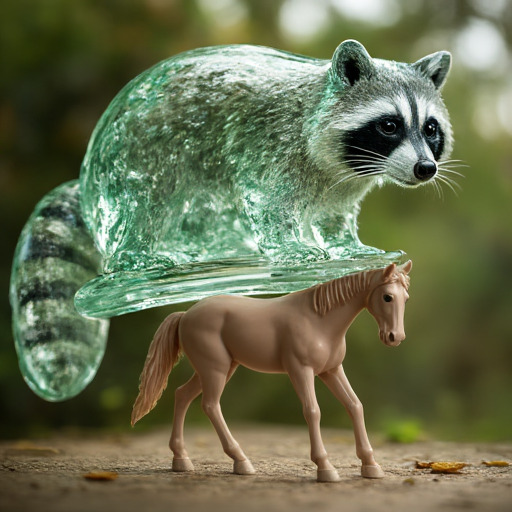} & \shours{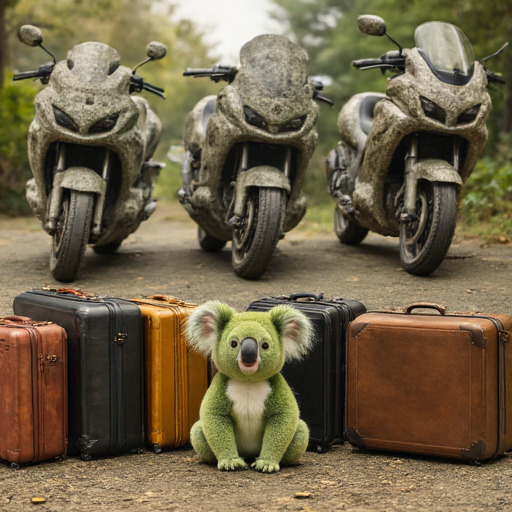} & \shours{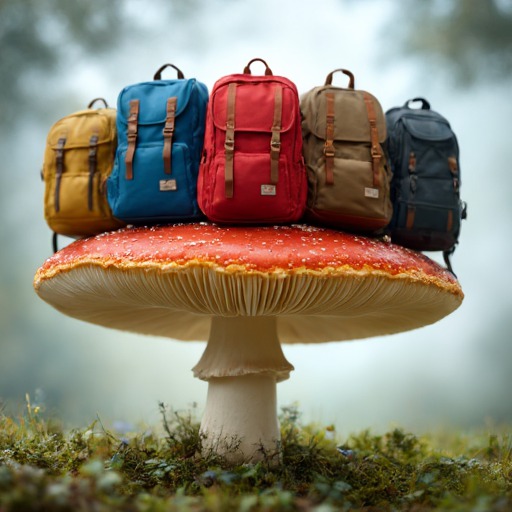} & \shours{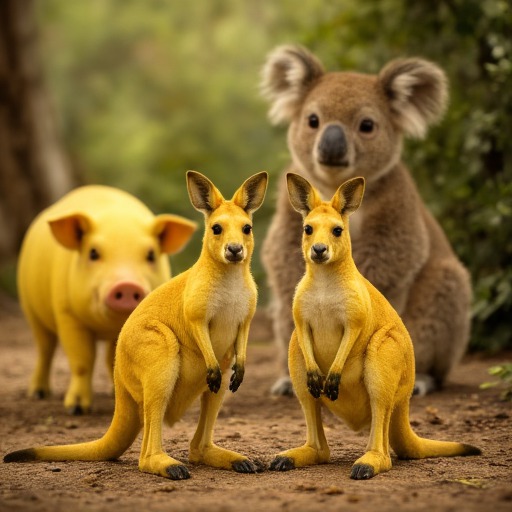} & \shours{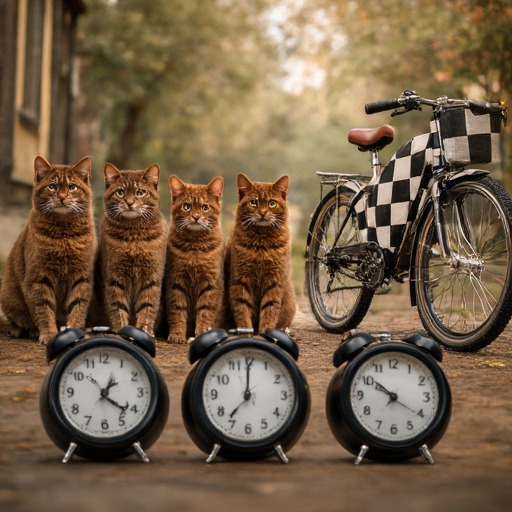} \\[1pt]
 & \shprompt{five red monkeys, and five glass donuts to the left of a metal dog}
 & \shprompt{a plastic horse under a glass raccoon}
 & \shprompt{five suitcases, and a green koala under three stone motorcycles}
 & \shprompt{a mushroom under five backpacks}
 & \shprompt{two yellow kangaroos in front of a yellow pig to the left of a brown koala}
 & \shprompt{a checkered bicycle to the right of four brown cats, and three black clocks} \\
\end{tabular}
\caption{\textbf{Qualitative results on GenEval-2 with FLUX.1-dev.} Pretrained FLUX.1-dev (top) and FlowMentor (bottom). Selected examples illustrate improvements in counting, attribute binding, and spatial relations.}
\label{fig:ge2-showcase}
\end{figure*}

\noindent\textbf{Training efficiency.}
FlowMentor requires only $98$ GPU-hours for policy training, while outperforming all competing methods across the three benchmarks. Flow-GRPO, multi-reward DiffusionNFT, and Flow-OPD require approximately $11.2\times$, $10.7\times$, and $46.9\times$ as much compute, respectively. FlowMentor's training efficiency stems from three factors.
\emph{(i) Guidance-free policy sampling.} Following Flow-GRPO-Fast and DiffusionNFT, we generate policy rollouts without classifier-free guidance (CFG), eliminating unconditional predictions at each denoising step. However, the policy still benefits from CFG through the Mentor's guided distillation targets.
We compute the Mentor's guided predictions only for states that pass the critic gate, avoiding the cost of applying CFG at every step of every rollout.

\emph{(ii) Unified latent supervision.} Independently trained reward models may favor competing objectives, leading to conflicting policy updates. FlowMentor derives both dense alignment rewards and distillation targets from a single Mentor operating directly in the policy's latent space, while avoiding image decoding and additional reward models.
\emph{(iii) Faster convergence.} We find that the Mentor's discriminative and generative signals complement each other during policy optimization. Joint RL and OPD accelerate alignment learning over RL alone (Fig.~\ref{fig:rl-opd}) and achieve higher compositional accuracy in fewer than half the training steps compared with regularization towards the pretrained model (Table~\ref{tab:teacher}).

\ifdefined\phantomsection\phantomsection\fi
\noindent\textbf{Efficient inference-time selection.}\label{sec:its}
We also evaluate the critic without updating the policy. We partially denoise $K$ candidates, score their latents at $t^\star=760$, and complete only the highest-scoring candidate (Sec.~\ref{sec:mentor-inference}). On GenEval-2, selecting from $16$ candidates raises the SD3.5-M score from $18.1$ to $32.24$ (Table~\ref{tab:its_ge2}). With eight candidates each, the Mentor improves composition over CLIPScore by $6.98$ points and is faster ($4.2$ vs.\ $7.3$ seconds). With $16$ candidates, it takes about as long as CLIPScore with eight and improves composition by $10.29$ points.

\begin{table}[!t]
\caption{\textbf{Transfer to larger backbones.} Zero-shot results on GenEval-2 after GE-1 training.}
\label{tab:backbone-transfer}
\centering
\footnotesize
\setlength{\tabcolsep}{2pt}
\renewcommand{\arraystretch}{1.1}
\begin{tabular*}{\columnwidth}{@{\extracolsep{\fill}}llcccc@{}}
\toprule
\multicolumn{2}{c}{Backbone} &
\multicolumn{2}{c}{GenEval-2~$\uparrow$} &
\multicolumn{2}{c}{HPSv3~$\uparrow$} \\
\cmidrule(r){1-2}\cmidrule(lr){3-4}\cmidrule(l){5-6}
Mentor & Policy & Base & RL+OPD & Base & RL+OPD \\
\midrule
\multirow{2}{*}{SD3.5-M}
& SD3.5-M     & 18.1 & \textbf{32.4} & 6.66 & \textbf{9.65} \\
& SD3.5-Large & 19.1 & \textbf{30.3} & 3.93 & \textbf{9.47} \\
\midrule
FLUX.1-dev & FLUX.1-dev & 21.1 & \textbf{39.5} & 7.89 & \textbf{10.10} \\
\bottomrule
\end{tabular*}
\end{table}

\begin{table}[!t]
\caption{\textbf{Scaling to more complex prompts.} GenEval-2 scores for open-weight generators~\citep{kamath2025geneval2}. FlowMentor updates only LoRA adapters during policy training.}
\label{tab:ge2-sota}
\centering
\footnotesize
\setlength{\tabcolsep}{3pt}
\renewcommand{\arraystretch}{1.05}
\begin{tabular*}{\columnwidth}{@{\extracolsep{\fill}}lcr@{}}
\toprule
Model & Backbone size & GenEval-2$\uparrow$ \\
\midrule
\multicolumn{3}{@{}l}{\textit{Open-weight baselines}} \\
SD3.5-M~\citep{stability2024sd35} & 2.5B & 18.1 \\
FLUX.1-dev~\citep{FLUX} & 12B & 21.1 \\
BAGEL + CoT~\citep{deng2025bagel} & 14B & 23.1 \\
Z-Image~\citep{zimage2025} & 6B & 31.0 \\
Nemotron-Labs-Image~\citep{nvidia2026nemotron} & 30B & 31.7 \\
Qwen-Image~\citep{wu2025qwenimage} & 20B & 33.8 \\
SenseNova-U1~\citep{diao2026sensenovau1} & 8B & 43.0 \\
SenseNova-U1.5~\citep{diao2026sensenovau15} & 8B & 55.0 \\
\midrule
\multicolumn{3}{@{}l}{\textit{GE-1 training, zero-shot}} \\
SD3.5-M + FlowMentor & 2.5B & 32.4 \\
FLUX.1-dev + FlowMentor & 12B & 39.5 \\
\midrule
\multicolumn{3}{@{}l}{\textit{GE-2 training}} \\
SD3.5-M + FlowMentor & 2.5B & 53.6 \\
FLUX.1-dev + FlowMentor & 12B & \textbf{64.5} \\
\bottomrule
\end{tabular*}
\end{table}

\begin{figure*}[t]
\centering
\includegraphics[width=\textwidth]{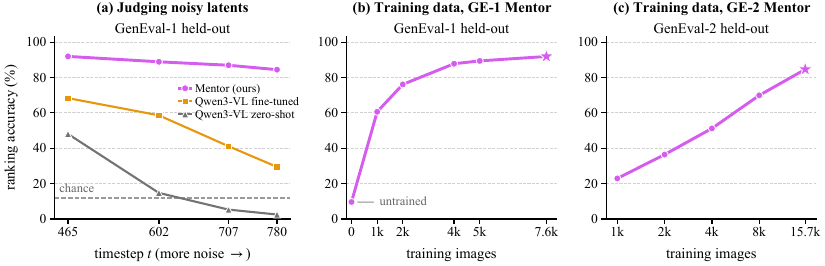}
\caption{\textbf{Mentor analysis.} (a) Ranking accuracy of the SD3.5-M Mentor and Qwen3-VL as noise increases. (b)-(c) Effect of training data size on the GE-1 and GE-2 Mentors, respectively. More complex compositions continue to benefit from additional training data.}
\label{fig:mentor}
\end{figure*}

\begin{table*}[!t]
\centering
\begin{minipage}[t]{\dimexpr(\textwidth-\columnsep)/2\relax}
\vspace{0pt}
\caption{\textbf{The Mentor as critic and generator.} We report the Mentor's strict ranking accuracy at $t=465$ and compare generation by the base model, the Mentor, and the RL+OPD policy.}
\label{tab:training-settings}
\centering
\footnotesize
\setlength{\tabcolsep}{1.1pt}
\renewcommand{\arraystretch}{1.12}
\begin{tabular*}{\columnwidth}{@{\extracolsep{\fill}}lcrrrrrr@{}}
\toprule
\multicolumn{2}{@{}l}{\textit{(a) GE-1 training}} &
\multicolumn{3}{c}{GenEval-1~$\uparrow$} &
\multicolumn{3}{c}{HPSv3~$\uparrow$}\\
\cmidrule(lr){3-5}\cmidrule(l){6-8}
Backbone & Rank & Base & Mentor & Policy & Base & Mentor & Policy\\
\midrule
SD3.5-M & 91.9\% & 76.0 & 90.0 & \textbf{94.9} & 7.84 & 10.03 & \textbf{11.43}\\
FLUX.1-dev & 93.3\% & 76.3 & 90.5 & \textbf{94.8} & 8.87 & 9.94 & \textbf{10.82}\\
\midrule
\multicolumn{2}{@{}l}{\textit{(b) GE-2 training}} &
\multicolumn{3}{c}{GenEval-2~$\uparrow$} &
\multicolumn{3}{c}{HPSv3~$\uparrow$}\\
\cmidrule(lr){3-5}\cmidrule(l){6-8}
Backbone & Rank & Base & Mentor & Policy & Base & Mentor & Policy\\
\midrule
SD3.5-M & 84.6\% & 18.1 & 44.7 & \textbf{53.6} & 6.66 & 8.27 & \textbf{10.53}\\
FLUX.1-dev & 94.4\% & 21.1 & 44.1 & \textbf{64.5} & 7.89 & 9.57 & \textbf{10.00}\\
\bottomrule
\end{tabular*}
\end{minipage}\hfill
\begin{minipage}[t]{\dimexpr(\textwidth-\columnsep)/2\relax}
\vspace{0pt}
\caption{Mentor objectives on SD3.5-M. We measure strict ranking accuracy on held-out GenEval-1-style examples and evaluate direct generation on GenEval-1 with CFG $4.5$.}
\label{tab:mentor-loss}
\centering
\footnotesize
\setlength{\tabcolsep}{0.8pt}
\renewcommand{\arraystretch}{1.08}
\begin{tabular*}{\columnwidth}{@{\extracolsep{\fill}}lccc rrr rr@{}}
\toprule
& \multicolumn{3}{c}{Training losses} & \multicolumn{3}{c}{\shortstack{Strict ranking\\accuracy (\%)$\uparrow$}} & \multicolumn{2}{c}{\shortstack{Direct\\generation}} \\
\cmidrule(lr){2-4}\cmidrule(lr){5-7}\cmidrule(l){8-9}
\scriptsize Model & \scriptsize BCE & \scriptsize gRank & \scriptsize FM & \scriptsize $t=465$ & \scriptsize $t=602$ & \scriptsize $t=780$ & \scriptsize Comp.$\uparrow$ & \scriptsize HPSv3$\uparrow$ \\
\midrule
Pretrained & -- & -- & -- & -- & -- & -- & 76.0 & 7.84 \\
\midrule
Flow matching & & & \checkmark & -- & -- & -- & 84.6 & 9.82 \\
Ranking & & \checkmark & & 87.5 & 88.3 & 81.7 & 2.7 & $-10.19$ \\
Score prediction & \checkmark & & & 88.9 & 87.5 & 74.4 & 89.8 & 9.04 \\
Score and ranking & \checkmark & \checkmark & & 90.0 & 87.2 & 79.2 & 87.8 & 8.08 \\
\midrule
Full Mentor & \checkmark & \checkmark & \checkmark & \textbf{91.9} & \textbf{88.9} & \textbf{84.4} & \textbf{90.0} & \textbf{10.03} \\
\bottomrule
\end{tabular*}
\end{minipage}
\end{table*}

\subsection{Comparison with Latent Reward Methods}
Table~\ref{tab:latent} compares the generation performance of policies optimized using different latent reward models. We evaluate compositional accuracy using the original GenEval-1 detector for consistency with the results reported by LPO and SLRM, and assess visual preference on Pick-a-Pic prompts using HPSv2.1 and HPSv3.
We use HPSv3 for its strong agreement with human preference rankings on HPDv3~\citep{ma2025hpsv3} and retain HPSv2.1 for comparison with prior work. Prior methods including LPO, SLRM/TAPO, and DiNa-LRM use human preference datasets containing $170$K to $800$K image pairs. Our Mentor learns from $7.6$K synthetic images with graded compositional negatives. On the original GenEval-1 detector, FlowMentor scores $92.68$, exceeding DeFlowCritic by $2.03$ points and the strongest preference-based baseline by $23.75$ points. Notably, even without explicit human preference supervision, FlowMentor achieves the highest HPSv3 score ($10.17$) and competitive HPSv2.1 performance.
These results demonstrate the effectiveness of training the Mentor with targeted compositional alignment combined with generative learning on high-quality images.

\subsection{Scaling Across Backbones and Prompt Complexity}
\label{sec:backbones}

\noindent\textbf{Transfer to larger backbones.}
SD3.5-M and SD3.5-Large share a latent space, so we reuse the SD3.5-M Mentor to train the larger policy. For FLUX.1-dev~\citep{FLUX}, we train a separate Mentor on the same $7.6$K images since its latent space is different from SD3.5-M. After GE-1 training, all three policies substantially improve over their base models in both composition and visual preference on GenEval-2 (Table~\ref{tab:backbone-transfer}).

\noindent\textbf{Training on more complex prompts.}
In the GE-2 setting, we expand the Mentor's training set from $7.6$K to $15.7$K images, adding prompts with up to $10$ compositional constraints. We use this Mentor to train the policy on GE-2-style prompts and evaluate on held-out prompts of similar complexity. Compared with GE-1 training, GenEval-2 scores rise by $21.2$ points to $53.6$ on SD3.5-M and by $25.0$ points to $64.5$ on FLUX.1-dev (Table~\ref{tab:ge2-sota}). The FLUX.1-dev policy exceeds the strongest open-weight baseline by $9.5$ points. Fig.~\ref{fig:ge2-showcase} shows examples.

\subsection{Ablations on Mentor Training}
\label{sec:mentor-analysis}

We evaluate the Mentor independently of policy optimization, both as a generator and as a critic of intermediate latents. We study how the training objectives affect both capabilities and how noise level and training set size affect the critic.

We measure discriminative performance using strict ranking accuracy, defined as the percentage of held-out images for which the matched prompt receives a strictly higher score than every associated negative prompt. We use all negative prompts for each held-out image, with $360$ images for GE-1 and $338$ for GE-2. Chance accuracy is $11.8\%$ for GE-1 and $5.1\%$ for GE-2. Unless otherwise specified, we report ranking accuracy at $t=465$.

\begin{figure*}[t]
\centering
\includegraphics[width=\textwidth]{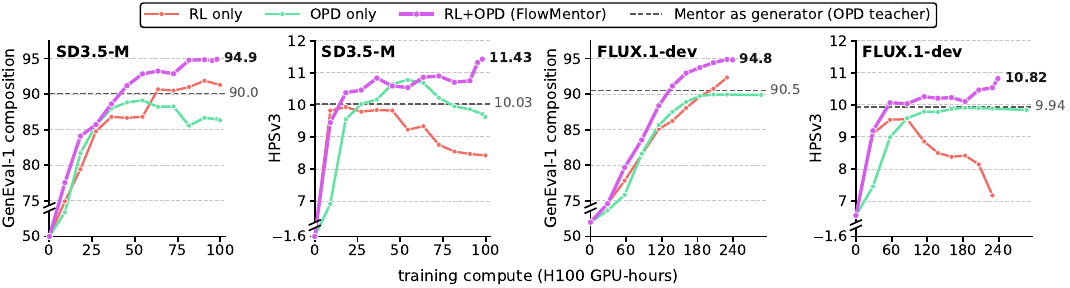}
\caption{\textbf{Effect of RL and OPD during GE-1 training.} GenEval-1 composition and HPSv3 for SD3.5-M (left pair) and FLUX.1-dev (right pair). RL alone uses the critic without distillation. OPD alone uses the guided Mentor without rewards. FlowMentor combines RL with gated OPD. Dashed lines show direct generation with the Mentor. Each curve starts from the unguided base model.}
\label{fig:rl-opd}
\end{figure*}

\noindent\textbf{Compositional assessment across noise levels.}
Fig.~\ref{fig:mentor}(a) compares the Mentor, which scores latents directly, with Qwen3-VL~\citep{Qwen3-VL}, which evaluates decoded images. As noise increases from $t=465$ to $t=780$, the ranking accuracy of Qwen3-VL drops from $68\%$ to $30\%$ even after fine-tuning on noisy images. The Mentor maintains accuracy above $84\%$ across these noise levels.

\noindent\textbf{Effect of training set size.}
Fig.~\ref{fig:mentor}b-c shows how ranking accuracy at $t=465$ varies with the size of the training set. On GE-1 compositions, performance begins to saturate after $4$K images, improving from $87.8\%$ to $91.9\%$ with $7.6$K images. More complex compositions exhibit substantially greater gains from additional data with GE-2 style image-text pairs. On held-out GE-2 examples containing $6$ to $10$ compositional constraints, the SD3.5-M Mentor's ranking accuracy increases from $22.9\%$ to $84.6\%$ as the training set grows from $1$K to $15.7$K images. With the same training data, the FLUX.1-dev Mentor achieves $94.4\%$ ranking accuracy (Table~\ref{tab:training-settings}), suggesting that larger backbones can learn more accurate compositional representations.

\noindent\textbf{Does learning to assess alignment improve generation?}
Training solely with the binary cross-entropy (BCE) loss on graded alignment scores improves GenEval-1 composition from $76.0$ to $89.8$, even without explicit generative supervision (Table~\mbox{\ref{tab:mentor-loss}}). This exceeds the score of $84.6$ achieved by flow matching alone on the same images. Since the critic and denoiser share the same backbone and LoRA adapters, this suggests that the representations learned for alignment assessment also benefit image generation.

However, discriminative supervision alone is less effective at preserving visual quality. Flow matching achieves a higher HPSv3 score than BCE alone ($9.82$ vs.\ $9.04$). Adding the ranking loss to BCE improves strict ranking accuracy at high noise levels, from $74.4\%$ to $79.2\%$ at $t=780$, although ranking supervision alone leads to generation collapse. Combining all three objectives yields the strongest overall Mentor, achieving $90.0$ on GenEval-1, $10.03$ on HPSv3, and strict ranking accuracy above $84\%$ across all three noise levels.

\noindent\textbf{Discriminative and generative capabilities.}
Across both backbones and training settings, the Mentor improves on the base model in both composition and visual preference (Table~\ref{tab:training-settings}). On GenEval-2, the composition score rises from $18.1$ to $44.7$ for SD3.5-M and from $21.1$ to $44.1$ for FLUX.1-dev.
On the held-out GenEval-2-style set, the SD3.5-M and FLUX.1-dev Mentors rank the matched prompt above all negative prompts for $84.6\%$ and $94.4\%$ of images, respectively (Table~\ref{tab:training-settings}). Yet when used directly as generators, both score below $45$ on GenEval-2. These results suggest that the Mentor can recognize correct compositions that it struggles to generate from noise.

\newcommand{\abw}{0.302\columnwidth}
\newcommand{\abimg}[1]{\includegraphics[width=\abw]{#1.jpg}}
\newcommand{\abours}[1]{{\setlength{\fboxsep}{0pt}\setlength{\fboxrule}{1.1pt}\color{oursbox}\fbox{\includegraphics[width=\dimexpr\abw-2.2pt\relax]{#1.jpg}}}}
\newcommand{\abrow}[1]{\rotatebox{90}{\parbox{\abw}{\centering\footnotesize #1}}}
\newcommand{\abprompt}[1]{\parbox[t]{\abw}{\centering\scriptsize\itshape #1}}
\begin{figure}[!t]
\centering
\setlength{\tabcolsep}{1.3pt}
\begin{tabular}{@{}c@{\hspace{3pt}}ccc@{}}
\abrow{Mentor} &
  \abimg{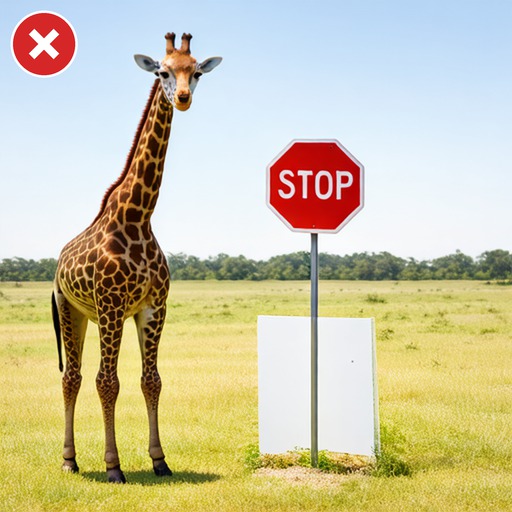} & \abimg{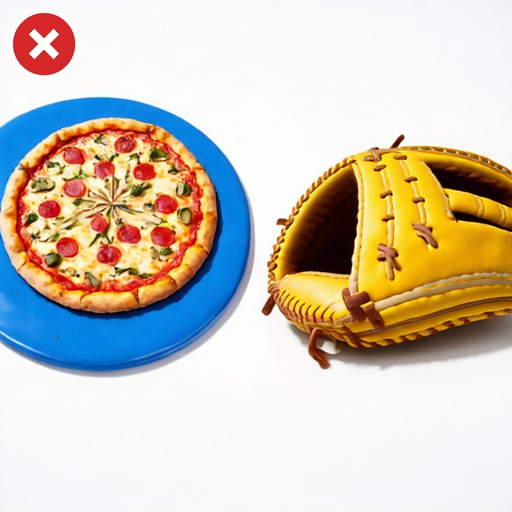} & \abimg{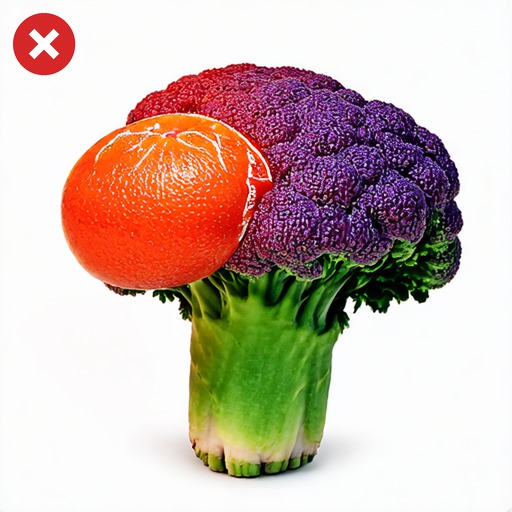} \\
\abrow{RL only} &
  \abimg{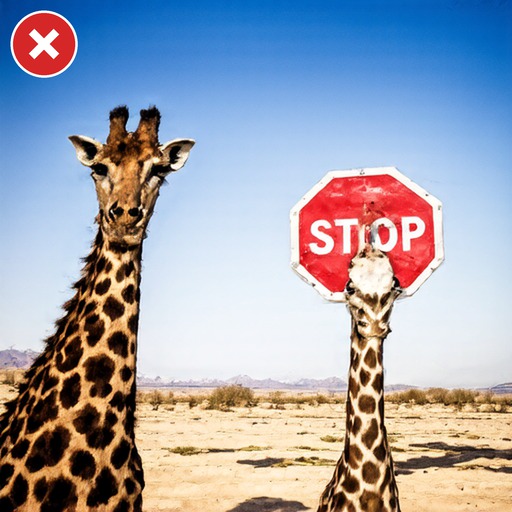} & \abimg{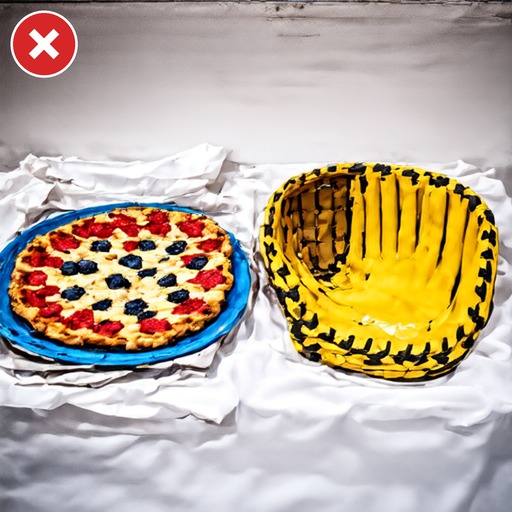} & \abimg{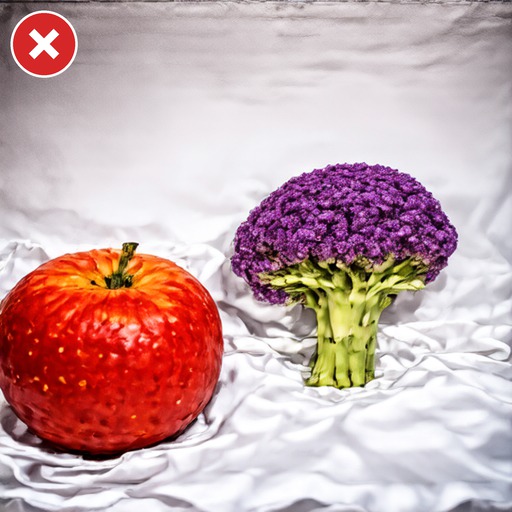} \\
\abrow{\textbf{RL+OPD (ours)}} &
  \abours{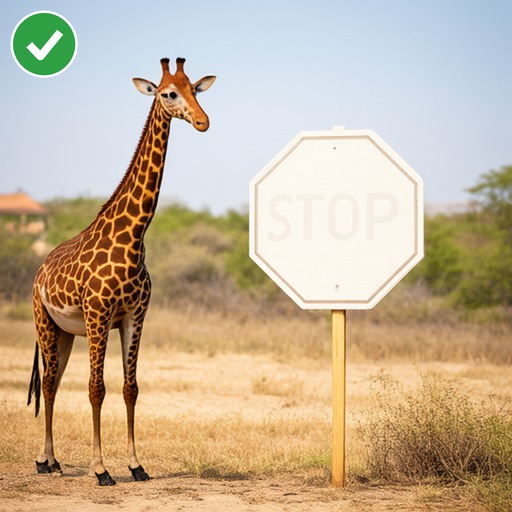} & \abours{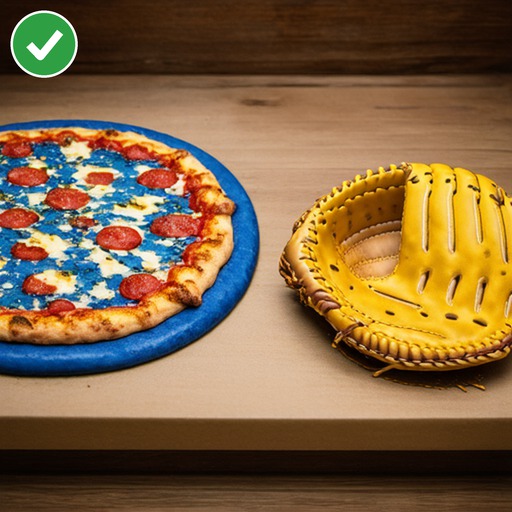} & \abours{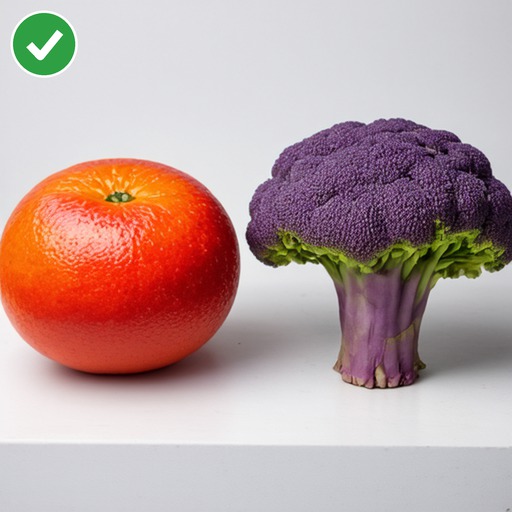} \\[1pt]
 & \abprompt{a brown giraffe and a white stop sign} & \abprompt{a blue pizza and a yellow baseball glove} &
   \abprompt{a red orange and a purple broccoli} \\
\end{tabular}
\caption{\textbf{Qualitative effects of RL and OPD on GenEval-1 (SD3.5-M).} Direct generation with the Mentor, and policies trained with RL alone and with FlowMentor (joint RL and OPD). The prefix ``a photo of'' is omitted from the prompts.}
\label{fig:ablation-visual}
\end{figure}

\subsection{Ablations on FlowMentor for Policy Training}
\label{sec:ablations}
\label{sec:beyond-mentor}

\noindent\textbf{Surpassing the generative teacher.}
RL uses the Mentor's scores to reinforce correct compositions discovered through policy exploration, while OPD transfers the Mentor's denoising predictions on well-aligned states. Across both backbones and training settings, the learned policies surpass their respective Mentors in compositional accuracy and visual preference (Table~\ref{tab:training-settings}). The largest gains in composition occur on GenEval-2, where the policies outperform their Mentors by $8.9$ points on SD3.5-M and $20.4$ points on FLUX.1-dev.

\noindent\textbf{Complementary roles of RL and OPD.}
We train SD3.5-M and FLUX.1-dev in the GE-1 setting with RL alone, OPD alone, and both objectives together (Fig.~\ref{fig:rl-opd}). On both backbones, the policy trained with RL alone surpasses the Mentor in composition, but HPSv3 declines as training progresses. This is consistent with the training objective, which rewards alignment without explicitly accounting for visual preference. OPD alone approaches the Mentor's performance. However, matching the teacher's predictions provides no explicit incentive to improve on them.

Adding OPD to RL improves visual quality significantly and accelerates compositional learning. On SD3.5-M, the joint policy surpasses the Mentor's composition score after $500$ steps, compared with $700$ for RL alone. We observe the same trend on FLUX.1-dev. We attribute this acceleration to the complementary supervision provided by the Mentor. While RL identifies which transitions to reinforce, OPD provides explicit denoising targets that guide the policy towards the Mentor's improved generative distribution. Fig.~\ref{fig:ablation-visual} compares generated images of different model variants.

\begin{table}[h]
\caption{Distillation ablations on SD3.5-M in the GE-1 setting. CFG applies to the teacher. The last row adds $80$ refinement steps to the gated policy.}
\label{tab:teacher}
\centering
\footnotesize
\setlength{\tabcolsep}{1.5pt}
\begin{tabular*}{\columnwidth}{@{\extracolsep{\fill}}lcccrrr@{}}
\toprule
Reference & CFG & Gate & $\beta$ & Steps & Comp.$\uparrow$ & HPSv3$\uparrow$ \\
\midrule
RL only & -- & -- & 0 & 1k & 91.9 & 8.47 \\
\midrule
Frozen base & \checkmark & $\times$ & 0.15 & 1k & 76.0 & 8.30 \\
Frozen base & \checkmark & $\times$ & 0.04 & 1k & 85.3 & 9.13 \\
Frozen base & \checkmark & $\times$ & 0.02 & 1k & 87.9 & 10.10 \\
Frozen base & \checkmark & $\times$ & 0.02 & 2.1k & 90.9 & 10.18 \\
\midrule
Mentor & $\times$ & $\times$ & 0.02 & 1k & 93.9 & 7.87 \\
Mentor & \checkmark & $\times$ & 0.02 & 1k & 93.4 & 10.82 \\
Mentor & \checkmark & \checkmark & 0.02 & 1k & 94.8 & 10.75 \\
+ refinement & \checkmark & \checkmark & -- & 1,080 & \textbf{94.9} & \textbf{11.43} \\
\bottomrule
\end{tabular*}
\end{table}

\noindent\textbf{Choice of distillation reference.}
We hold the latent critic and RL configuration fixed and vary the teacher on SD3.5-M (Table~\ref{tab:teacher}). At $\beta=0.02$, distilling the guided base model improves HPSv3 over RL alone but slows compositional learning. Even after $2{,}100$ steps, the policy scores $90.9$ on GenEval-1, below the $91.9$ reached by RL alone in $1{,}000$ steps.
At $1{,}000$ steps, replacing the guided base model with the guided Mentor raises composition from $87.9$ to $93.4$ and HPSv3 from $10.10$ to $10.82$. The adapted teacher thus supports the alignment objective while improving visual preference.

\noindent\textbf{Guidance, gating, and refinement.}
Applying CFG to the Mentor's denoising predictions raises HPSv3 from $7.87$ to $10.82$. Critic-gated distillation further improves compositional accuracy from $93.4$ to $94.8$ by selectively transferring the Mentor's predictions on well-aligned states. The gate helps prevent the policy from inheriting compositional errors from the Mentor. The final refinement stage further improves HPSv3 to $11.43$ while preserving compositional accuracy.

\noindent\textbf{Look-ahead timestep.}
We compare the default ODE look-ahead timestep $t^\star=602$ with $790$, $858$, and a randomly sampled target. Across these choices, the GenEval-1 score varies by less than one point and HPSv3 by less than $0.3$.

\section{Conclusion}
\label{sec:conclusion}

We introduced \emph{FlowMentor}, a unified framework for reinforcement learning and on-policy distillation in text-to-image generation. At its core is the \emph{Mentor}, a pretrained flow-matching generator adapted through joint image-text alignment and flow-matching objectives to serve as both a latent dense critic and an improved generative teacher. FlowMentor exploits both capabilities of the Mentor through dense latent rewards and critic-gated on-policy distillation. A key insight is that the Mentor can recognize correct compositions that it struggles to generate itself. RL reinforces such compositions discovered through policy exploration, while OPD transfers the Mentor's improved generative distribution and accelerates policy learning. Together, these objectives enable the learned policies to surpass their own Mentors in both compositional accuracy and visual preference. FlowMentor outperforms existing RL and distillation methods across three benchmarks, with competing multi-reward and multi-teacher approaches requiring approximately $11$-$46\times$ as much policy training compute. When trained on more complex prompts, FlowMentor with FLUX.1-dev scores $64.5$ on GenEval-2, setting a new state of the art.

\ifCLASSOPTIONcompsoc
  \section*{Acknowledgments}
\else
  \section*{Acknowledgment}
\fi
This work was granted access to the HPC resources of IDRIS under the allocation AD011014688R2 made by GENCI. It was funded in part by the French government under management of Agence Nationale de la Recherche as part of the ``France 2030'' program, reference https://doi.org/10.67599/ANR-23-IACL-0008 (PR[AI]RIE-PSAI projet), and Paris Île-de-France Région in the frame of the DIM AI4IDF. Cordelia Schmid would like to acknowledge the support by the Körber European Science Prize. Generative AI tools (Claude and ChatGPT) were used to draft and edit text in the manuscript and to assist with the code. The authors reviewed and edited all content and take full responsibility for it.

\bibliographystyle{IEEEtran}
\bibliography{refs}

\end{document}